\documentclass[preprint,nopreprintline,12pt, a4paper]{elsarticle}

\usepackage{amssymb}
\usepackage{hyperref}
\usepackage{lineno} 
 
\usepackage{listings}
\usepackage{xcolor}
\begin{document}
\renewcommand{\labelenumii}{\arabic{enumi}.\arabic{enumii}}

\begin{frontmatter}



\title{FinchGE: A Modular Python Library for Grammatical Evolution}


\author[label1]{Sudarshan Pant\corref{cor1}\fnref{orcid1}}
\ead{sudarshan.pant@ucd.ie}
\fntext[orcid1]{ORCID: \url{https://orcid.org/0000-0002-2385-9673}}

\author[label1]{Michael O'Neill\fnref{orcid2}}
\fntext[orcid2]{ORCID: \url{https://orcid.org/0000-0001-8734-417X}}

\address[label1]{UCD Natural Computing Research and Applications Group, University College Dublin, Dublin, Ireland}

\cortext[cor1]{Corresponding author.}

\begin{abstract}
Grammatical Evolution (GE) is an evolutionary algorithm that uses context-free grammars to map genotypes to well-structured solution phenotypes. Although GE is widely adopted in evolutionary computing research, the lack of sufficient flexibility and modularity in available libraries limits its further adoption. To address this issue, we introduce FinchGE, an open-source Python library with a modular architecture allowing customisation of algorithm definitions, search operators, and optimisation strategies. FinchGE also includes built-in utilities for experimentation with parallel execution and checkpointing support. We validated FinchGE against the established PonyGE2 framework on three symbolic regression benchmarks, finding no statistically significant difference in any of the 12 benchmark/initialiser comparisons. FinchGE is thoroughly documented and is available under the MIT license at \url{https://github.com/finchGE/finchge}, with documentation at \url{https://finchge.readthedocs.io}.
\end{abstract}

\begin{keyword}
Grammatical Evolution \sep Evolutionary Computing \sep Genetic Programming



\end{keyword}

\end{frontmatter}


\section{Motivation and significance}

Grammatical Evolution (GE) is an evolutionary algorithm that applies the principles of natural selection to automatically generate structured solutions. GE introduces a genotype-to-phenotype mapping process driven by a formal grammar \cite{moneill2003}. This characteristic has enabled its successful application in a wide range of domains, including symbolic regression, optimisation, and program synthesis. 

The growing interest in GE has led to its implementation in various programming languages, such as Java~\cite{moneill2008geva}, R~\cite{farzad2015gramevol}, MATLAB~\cite{raja2020gelab} and Python \cite{fentonPonyge2017, dlimagrape2022}. Given Python's growing dominance in scientific computing and machine learning, a modern, flexible Python library for GE is valuable for both research and application, yet existing options have notable limitations. PonyGE2 \cite{fentonPonyge2017}, while a significant and widely-used experimentation framework in GE research, has been noted for its monolithic architecture, which can hinder extensibility and adaptation \cite{vu2021}. GRAPE (Grammatical Algorithms in Python for Evolution) \cite{dlimagrape2022} offers a different approach but its design priorities do not always align with the need for modular, library-first integration. More general evolutionary computation frameworks like DEAP (Distributed Evolutionary Algorithms in Python) \cite{fortin2012deap} exist but they are not specialised for GE and thus require boilerplate code to implement grammar-based mapping, which can be error-prone and can obscure the core logic of GE experiments. To address these limitations, we introduce FinchGE, an open-source Python library designed to provide a flexible and user-friendly framework for grammatical evolution. 

FinchGE is built with modularity and extensibility in mind, allowing users to define and modify key components such as mutation strategies, selection mechanisms, and fitness evaluation. Such modular design enables users to easily experiment with different configurations and to develop novel approaches. The library supports grammars in Backus-Naur Form (BNF), making it easy to specify domain-specific constraints. Additionally, FinchGE provides features such as parallel execution and built-in benchmarking tools to improve performance and facilitate reproducibility.

\section{Software description}

FinchGE uses a familiar Python ecosystem of standard and scientific libraries such as NumPy and Matplotlib. It is fully compatible with versions of Python 3.10 onwards and is designed using an object-oriented programming paradigm to encourage modularity and code reuse. The code follows PEP 8 \cite{vanrossum2001pep} style guidelines and includes type hints compatible with mypy. Code quality is enforced through Black formatting, Flake8 linting, and pre-commit hooks, alongside a test suite of over 890 tests run via continuous integration on every change. The FinchGE package is published on the Python Package Index (PyPI) and can be installed using the command \texttt{pip install finchge}. Documentation is available at \url{https://finchge.readthedocs.io}.

\subsection{Software architecture}

\begin{figure}[htbp]
  \centering
  \includegraphics[width=1\textwidth]{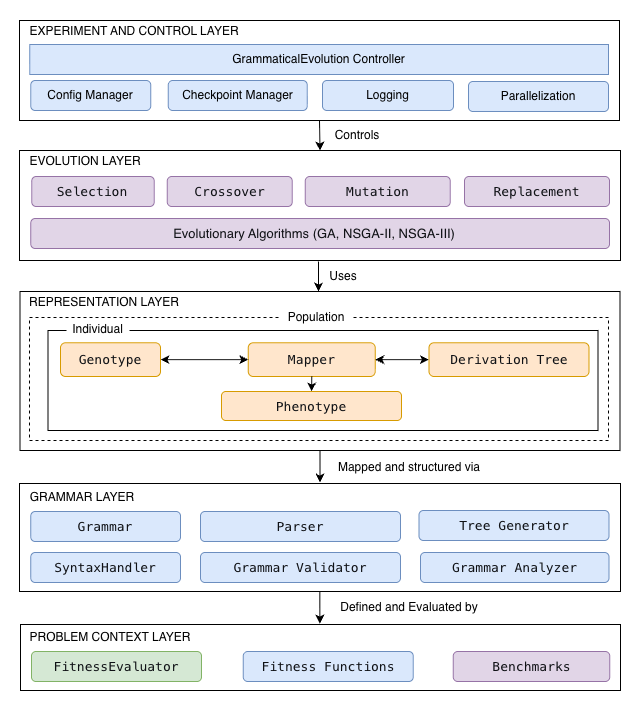}
  \caption{FinchGE's five-layer architecture: grammar, representation, evolutionary, problem context, and control/experiment layers, each communicating with adjacent layers through defined interfaces.}
  \label{fig:architecture}
\end{figure}

FinchGE is designed as a modular, layered framework for Grammatical Evolution (GE), emphasising explicit composition and extensibility, as shown in Figure~\ref{fig:architecture}.

The \textit{FinchGE} architecture is organised broadly into five conceptual layers: the grammar layer, representation layer, evolutionary layer, problem context layer, and control and experiment layer. Each layer exposes well-defined interfaces and communicates with adjacent layers through explicit data structures and APIs. This design allows users to modify or extend components within a layer without affecting other layers.

\subsubsection{Grammar layer}

The grammar layer defines the structure of allowable solutions: a formal grammar specification in BNF describes the syntactic rules that valid phenotypes must follow. FinchGE's \texttt{GrammarParser} class reads this specification and parses it into a derivation tree, ensuring that every generated phenotype conforms to the grammar's structure. Writing a BNF grammar by hand can mean spelling out long lists of alternatives, for example every integer from 0 to 50, so FinchGE's syntax handlers, such as \texttt{RangeHandler}, \texttt{ArraySliceHandler}, and \texttt{SymbolicVariableHandler}, let shorthand notation like \texttt{0..50} or \texttt{x[0..4]} expand automatically into the full set of terminals, keeping grammars concise and readable.

\subsubsection{Representation layer}

The representation layer determines how candidate solutions are encoded and interpreted. FinchGE supports two representations for individuals: integer genomes (codons) mapped to phenotypes through a context-free grammar, in the traditional Grammatical Evolution style, and derivation trees, which variation operators can manipulate directly.

Traditionally, Grammatical Evolution represents individuals as linear integer genomes which are mapped to derivation trees during phenotype construction \cite{moneill2003}. When tree-based variation operators are applied, though, maintaining consistency between genome and tree representations becomes problematic, as the variation operations on trees can invalidate previously stored genomes. FinchGE addresses this by adopting a lazy dual-representation strategy in which either the genome or the derivation tree serves as the authoritative representation, and the alternate form is generated only when required. The \texttt{GenotypeMapper} class acts as a two-way converter between the genome and derivation tree representation.

\subsubsection{Evolutionary layer}

Selection, variation, and replacement all happen in the evolutionary layer. It provides a range of single-objective algorithms, standard and steady-state genetic algorithms \cite{syswerda1991steadystate}, (1+1), ($\mu$+$\lambda$), and ($\mu$,$\lambda$) Evolution Strategies \cite{beyer2002es}, a Memetic Algorithm \cite{moscato1989memetic}, an Island Model GA \cite{tanese1989islandga}, and the Clonal Selection Algorithm (CLONALG) \cite{decastro2002clonalg}, alongside multi-objective algorithms based on non-dominated sorting genetic algorithm (NSGA) methods, NSGA-II \cite{deb2002nsga2}
and NSGA-III \cite{deb2013nsga3}. It also includes eight selection strategies (including tournament, roulette-wheel, rank, truncation, and standard and epsilon Lexicase selection), four crossover strategies, eight mutation strategies, and three replacement strategies, each independent of the problem domain and the representation details.

\subsubsection{Problem context layer}

Task-specific configuration, the data, the fitness functions, and the \texttt{FitnessEvaluator} that connects them, belongs to the problem context layer. The \texttt{FitnessEvaluator} orchestrates fitness functions, caching, parallel execution, and benchmark runners, decoupling evaluation from the evolutionary loop so custom fitness logic can be added through the \texttt{GEFitnessFunction} interface without touching core evolutionary components.

\begin{figure}[htbp]
  \centering
  \includegraphics[width=1\textwidth]{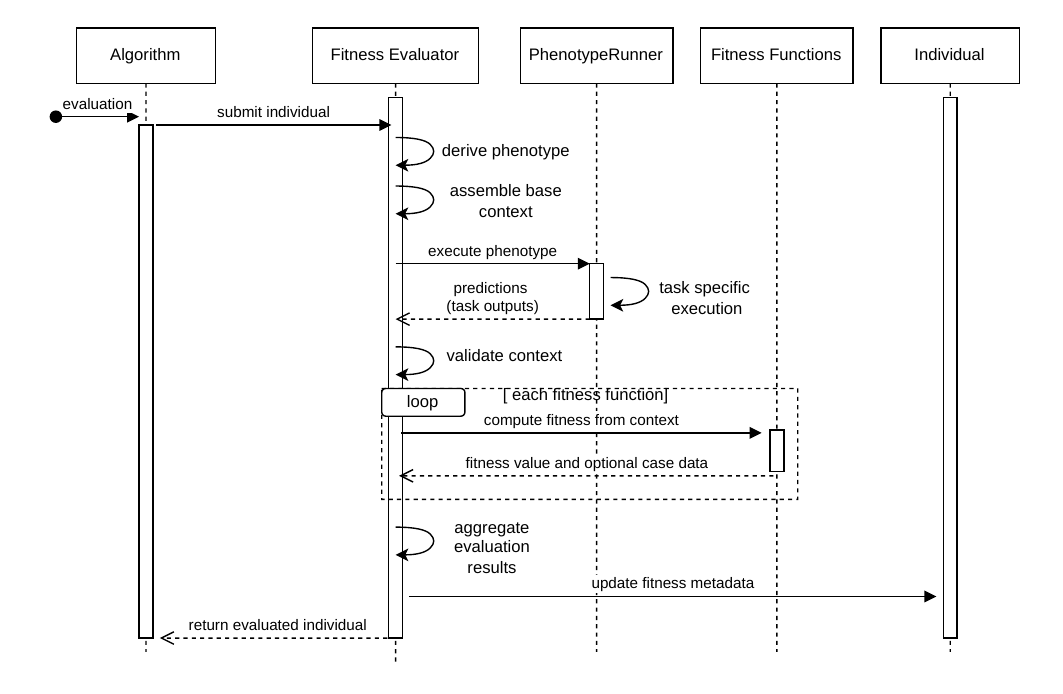}
  \caption{Sequence diagram of evaluation in FinchGE. The FitnessEvaluator constructs the evaluation context, delegates phenotype execution to the runner, validates the returned context against fitness-function requirements, and aggregates the resulting fitness values before updating the individual.}
  \label{fig:seq_fitness_evaluation}
\end{figure}

Phenotype execution and fitness computation are decoupled through an evaluation context: the \texttt{FitnessEvaluator} builds a context holding the phenotype, which \texttt{PhenotypeRunner} executes and populates with task-specific outputs such as predictions or model artifacts. Fitness functions read what they need from this context and return standardised fitness objects, optionally including per-case data for Lexicase selection; the \texttt{FitnessEvaluator} then validates, aggregates, and updates the individual. This keeps runners and fitness functions independent, with the context acting as the contract between them, illustrated in Figure~\ref{fig:seq_fitness_evaluation}.

\subsubsection{Control and experiment layer}

Sitting above all other layers, the control and experiment layer manages the overall evolutionary process and experiment execution. Although the layered architecture allows users to run the evolutionary loop manually by directly using individual components, FinchGE also provides a built-in controller that handles the evolutionary loop, logging and experiment management. The \texttt{GrammaticalEvolution} class serves as the main entry point for running experiments in FinchGE. FinchGE supports both programmatic and file-based configurations for experiment setup. The configuration files (in YAML or INI format) are parsed and validated by the \texttt{FinchConfig} class, which provides a structured configuration object to the experiment controller. The experiment controller is also responsible for handling logging and checkpointing during the experiment execution.

\subsection{Software functionalities}

FinchGE provides various functionalities required to define, execute, and analyse Grammatical Evolution experiments. Users can combine different grammars, initialisation strategies, evolutionary operators and algorithms. The core functional modules of FinchGE are summarised in Table \ref{table:functionalities}.

\begin{table}[htbp]
\resizebox{\textwidth}{!}{%
\begin{tabular}{|p{3cm}|p{6cm}|p{5cm}|}
\hline
\textbf{Functionality} & \textbf{Key Components} & \textbf{Description} \\
\hline
Grammar Handling & \texttt{Grammar}, \texttt{GenotypeMapper} & Parse BNF grammars, manage derivation trees, and map integer genotypes to phenotypes with wrapping and depth control. \\
\hline
Initialisation & \texttt{RandomGenomeInitialiser}, RVD, Full, Grow, RHH, PTC2, PTC2D &  Generate initial populations using diverse strategies, from random genomes to probabilistically controlled derivation trees. \\
\hline
Evolutionary Core  & \texttt{GrammaticalEvolution}; GA, Steady-State GA, (1+1)/($\mu$+$\lambda$)/($\mu$,$\lambda$) ES, Memetic GA, Island GA, CLONALG, NSGA-II, NSGA-III & Ten single- and multi-objective algorithms, plus eight selection, four crossover, eight mutation, and three replacement strategies, combined through stateless, customisable operator interfaces.\\
\hline
Fitness Evaluation & \texttt{FitnessEvaluator}, \texttt{GEFitnessFunction} (MSE, RMSE, MAE, Accuracy, Cross-Entropy, Hinge Loss, Reward, etc.) & Decouple evaluation from evolution, with support for custom fitness functions, data handling, and optional evaluation caching. \\
\hline
Benchmarks & Regression, Logic, Control problem suites & Built-in benchmark problems spanning symbolic regression (Nguyen, Keijzer, Vladislavleva), Boolean logic (Multiplexer), and control tasks (Cart Pole, Maze, Santa Fe Trail) for out-of-the-box experimentation. \\
\hline 
State Management & Checkpointing, Logging & Provide deterministic checkpointing for resumable runs, and detailed logging. \\ 
\hline 
\end{tabular}%
}
\caption{Core Functional Modules of FinchGE}
\label{table:functionalities}
\end{table}

At the core of the library is support for context-free grammars specified in a BNF syntax. These grammars are parsed into an internal representation that distinguishes terminals and non-terminals, supporting both direct genotype-to-phenotype mapping and derivation tree construction. Utility functions allow users to extract structural properties of a grammar such as recursion and termination characteristics, which are useful for controlling initialisation and the evolutionary process. Candidate solutions are represented as integer genomes that are mapped to phenotypes via grammar-driven expansion. The mapping process supports essential GE semantics, including codon wrapping and depth limits.

FinchGE implements multiple population initialisation strategies to preserve diversity and improve solution quality. Besides \texttt{RandomGenomeInitialiser}, which is the standard approach of generating random integer genomes with a fixed length, the library includes several tree-based and probabilistic initialisation strategies. The \texttt{RVDInitialiser} can be configured to use the Random initialisation with Valids and No Duplicates (RVD) method, which rejects invalid phenotypes and duplicates during initialisation to enhance population diversity \cite{nicolau2017}.

For tree-based representations, FinchGE supports classic methods like Full and Grow \cite{koza92}, as well as Ramped Half-and-Half (RHH) initialisation, an adaptation of Koza's tree-based RHH method \cite{koza92} for grammar-based systems following Ryan and Azad's Sensible Initialisation approach \cite{ryanazad2003} and PI-Grow \cite{faganpigrow2016}. More sophisticated control over tree size is provided through Probabilistic Tree Creation 2 (PTC2) \cite{luke2000ptc2, harper2010} and its depth-constrained extension (PTC2D) \cite{nicolau2017}, allowing users to generate populations with specific structural regularities. Once a population is initialised, the evolutionary process is driven by a composable, adaptable algorithm framework.

The \texttt{FitnessEvaluator} interface simplifies testing and allows efficient evaluation of multiple objective functions, along with optional performance enhancements such as a caching mechanism and parallel evaluation. It is also responsible for handling the data associated with the problem context.
 
FinchGE supports both programmatic and file-based configuration using Python dictionaries, INI files or YAML files. This approach ensures that experiments can be easily reproduced, inspected and modified without coupling configuration logic to the core evolutionary components. The framework also provides utilities for logging the evolutionary process and inspecting results.

FinchGE provides deterministic checkpointing to support long-running grammatical evolution experiments. At configurable intervals, the framework serialises the complete evolutionary state, including the population, algorithm state, and the internal states of both Python and NumPy random number generators. Interrupted runs can therefore be resumed without altering the evolutionary trajectory, and hashed experiment parameters prevent accidental resumption under inconsistent settings.

\section{Validation}

To assess whether FinchGE reproduces results consistent with an established implementation, we compare FinchGE (version \texttt{v1.0.1-beta16}) against PonyGE2~\cite{fentonPonyge2017} (master branch, commit \texttt{0e32c16}, 20 July 2025) on three symbolic regression benchmarks: Nguyen-6~\cite{uy2011benchmark}, Keijzer-6~\cite{keijzer2003}, and Vladislavleva-4~\cite{vladislavleva2009}. Both libraries use identical grammars and identical training and test data. The comparison relies on four initialisation techniques common to both frameworks: uniform random genome, RVD, RHH, and PI-Grow. Two additional methods exclusive to FinchGE (PTC2 and PTC2D) are addressed independently in Section~\ref{sec:validation-ablation} as PonyGE2 does not currently offer them. Both libraries use a population size of 200, 100 generations, tournament selection with tournament size 2, crossover probability 0.75, mutation probability 0.01, an elite size of 2, and a maximum derivation-tree depth of 30. Each configuration is run with 30 seeds. Fitness is mean squared error, computed identically in both libraries. Following standard practice, search on Nguyen-6 and Vladislavleva-4 is driven by fitness on a training set of 20 points, with a held-out test set of 1000 points reserved for final generalisation checks. Keijzer-6 is a discrete function, defined only at positive integers, so it is instead evaluated on its native grid from Keijzer~\cite{keijzer2003} (50 training points, 120 test points), which both PonyGE2's own shipped dataset for this problem and our FinchGE implementation use; forcing it onto the same 20/1000-point convention as the other two benchmarks would mean approximating a different, continuously-extended function rather than sampling the original one more sparsely.

\subsection{Comparison with PonyGE2}\label{sec:validation-comparison}
For each benchmark and shared initialisation strategy, final training-set fitness after 30 seeds is compared between FinchGE and PonyGE2 using a two-sided Mann-Whitney-Wilcoxon test with $p$-values Holm-Bonferroni corrected across the 12 comparisons.

\begin{table}[htbp]
\small
\begin{tabular}{|l|l|l|l|l|}
\hline
\textbf{Benchmark} & \textbf{Init.} & \textbf{FinchGE} & \textbf{PonyGE2} & \textbf{$p_{corr}$} \\
\hline
Nguyen-6        & Uniform & 0.09843 $\pm$ 0.06551 & 0.12773 $\pm$ 0.05925 & 1.0000 \\
\hline
Nguyen-6        & RVD     & 0.06271 $\pm$ 0.03766 & 0.07418 $\pm$ 0.05329 & 1.0000 \\
\hline
Nguyen-6        & RHH     & 0.00687 $\pm$ 0.00605 & 0.00705 $\pm$ 0.00756 & 1.0000 \\
\hline
Nguyen-6        & PI-Grow & 0.00934 $\pm$ 0.01177 & 0.00970 $\pm$ 0.00991 & 1.0000 \\
\hline
Keijzer-6       & Uniform & 0.03472 $\pm$ 0.12444 & 0.06015 $\pm$ 0.19591 & 1.0000 \\
\hline
Keijzer-6       & RVD     & 0.00768 $\pm$ 0.00152 & 0.00730 $\pm$ 0.00230 & 1.0000 \\
\hline
Keijzer-6       & RHH     & 0.00174 $\pm$ 0.00217 & 0.00279 $\pm$ 0.00327 & 1.0000 \\
\hline
Keijzer-6       & PI-Grow & 0.00129 $\pm$ 0.00149 & 0.00173 $\pm$ 0.00194 & 1.0000 \\
\hline
Vladislavleva-4 & Uniform & 0.01303 $\pm$ 0.00144 & 0.01321 $\pm$ 0.00108 & 1.0000 \\
\hline
Vladislavleva-4 & RVD     & 0.01281 $\pm$ 0.00168 & 0.01308 $\pm$ 0.00139 & 1.0000 \\
\hline
Vladislavleva-4 & RHH     & 0.00685 $\pm$ 0.00226 & 0.00746 $\pm$ 0.00242 & 1.0000 \\
\hline
Vladislavleva-4 & PI-Grow & 0.00637 $\pm$ 0.00142 & 0.00702 $\pm$ 0.00216 & 1.0000 \\
\hline
\end{tabular}
\caption{FinchGE vs PonyGE2 final training-set fitness (MSE, mean $\pm$ std over 30 seeds) per benchmark and shared initialiser, with Holm-Bonferroni-corrected Mann-Whitney-Wilcoxon $p$-values. None of the 12 comparisons reach significance at $\alpha = 0.05$.}
\label{table:validation-results}
\end{table}

\begin{figure}[htbp]
  \centering
  \includegraphics[width=1\textwidth]{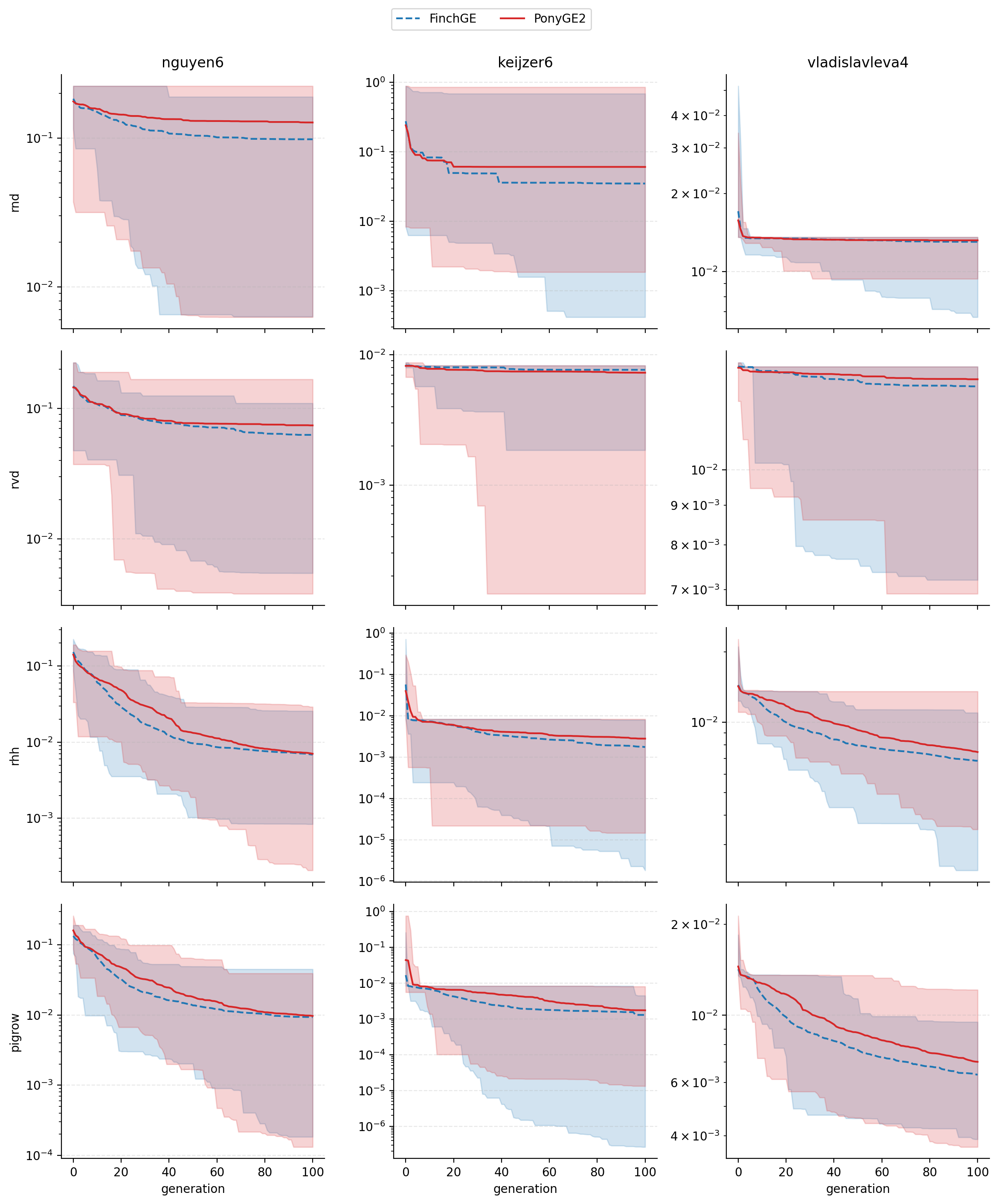}
  \caption{Best training fitness (MSE, log scale) per generation, FinchGE (dashed) vs PonyGE2 (solid), across all three benchmarks (columns) and four shared initialisation strategies (rows). Shaded bands show the min/max range across 30 seeds. }

  \label{fig:fig_fitness_convergence}
\end{figure}

As shown in Table~\ref{table:validation-results}, FinchGE shows no significant difference from PonyGE2 in any of the 12 comparisons after Holm-Bonferroni correction for multiple testing (Mann-Whitney-Wilcoxon, corrected $\alpha = 0.05$) across the three benchmarks and four shared initialisation strategies. The two comparisons with the lowest uncorrected $p$-values, Nguyen-6 under Uniform (0.0984 vs 0.1277, $p$ = 0.1079) and Vladislavleva-4 under Uniform (0.0130 vs 0.0132, $p$ = 0.1168), both favour FinchGE but fall well short of significance even before correction. To assess whether these non-significant results reflect genuine equivalence rather than low statistical power, we additionally computed Cliff's delta for all 12 comparisons: 11 favour FinchGE and 1 favours PonyGE2, and every effect size is negligible or small in magnitude, with the largest (Nguyen-6/Uniform, $\delta = -0.24$; Vladislavleva-4/Uniform, $\delta = -0.22$) both favouring FinchGE. To check generalisation rather than training fit alone, we additionally re-evaluated each seed's final best individual on the held-out test set. Consistent with the training-set comparison, all 12 benchmark/initialiser combinations show no significant difference in test-set fitness after Holm-Bonferroni correction. Figure~\ref{fig:fig_fitness_convergence} shows the corresponding convergence behaviour across all three benchmarks and four initialisers.

\subsection{FinchGE-specific ablations}
\label{sec:validation-ablation}

\begin{figure}[htbp]
    \centering
    \includegraphics[width=\linewidth]{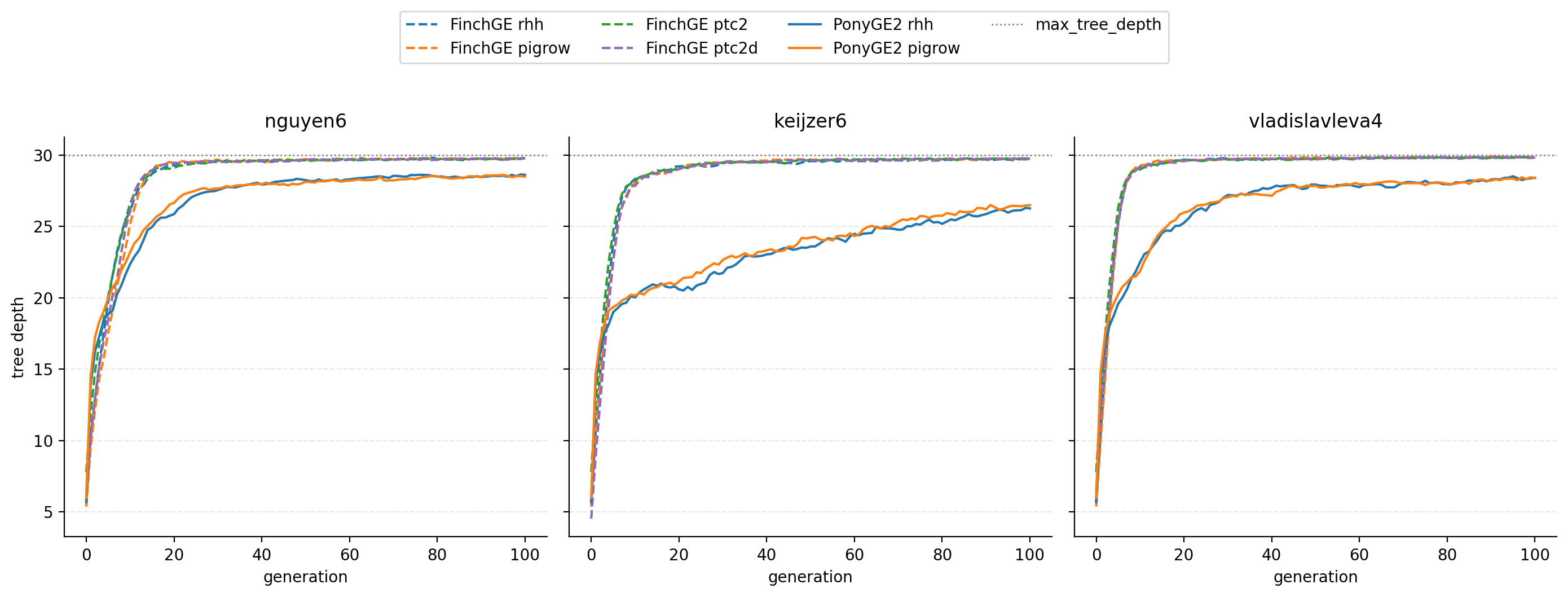}
    \caption{Mean derivation-tree depth per generation, averaged over 30 seeds, for each tree-based initialiser (RHH, PI-Grow, PTC2, PTC2D; PTC2 and PTC2D have no PonyGE2 equivalent). Colour identifies the initialiser, line style identifies the library (dashed = FinchGE, solid = PonyGE2). The dotted line marks the configured maximum derivation-tree depth (30).}
    \label{fig:tree_depths}
\end{figure}

All four tree-based initialisers (RHH, PI-Grow, PTC2, PTC2D) respect the configured maximum derivation-tree depth throughout evolution, verified across all 30 seeds and 3 benchmarks with no depth-cap violations. Figure~\ref{fig:tree_depths} shows mean tree depth per generation for each initialiser, approaching but never exceeding the configured cap.

For genome-based initialisers, FinchGE and PonyGE2 are broadly comparable in wall-clock time, within about 25\% of one another in either direction across the three benchmarks. For tree-based initialisers, FinchGE is consistently faster: 1.7--4.6 times faster than PonyGE2 across all six benchmark/initialiser combinations.

FinchGE additionally provides PTC2 and depth-limited PTC2D initialisation, giving finer control over initial tree-size distribution than PonyGE2's four available initialisation strategies. Table~\ref{table:validation-ptc2} shows that final fitness under both is broadly comparable to the shared-initialiser results in Section~\ref{sec:validation-comparison}, indicating these additional strategies are useful alternatives.

\begin{table}[htbp]
\small
\begin{tabular}{|l|l|l|l|l|}
\hline
\textbf{Benchmark} & \textbf{Init.} & \textbf{Mean} & \textbf{Min} & \textbf{Max} \\
\hline
Keijzer-6       & PTC2  & 0.001353 & 0.000005 & 0.008280 \\
\hline
Keijzer-6       & PTC2D & 0.001824 & 0.000030 & 0.007932 \\
\hline
Nguyen-6        & PTC2  & 0.007925 & 0.000029 & 0.083004 \\
\hline
Nguyen-6        & PTC2D & 0.008891 & 0.000095 & 0.057904 \\
\hline
Vladislavleva-4 & PTC2  & 0.007108 & 0.002849 & 0.011445 \\
\hline
Vladislavleva-4 & PTC2D & 0.006342 & 0.001617 & 0.010444 \\
\hline
\end{tabular}
\caption{FinchGE-only initialisation strategies: final training-set fitness (MSE) under PTC2 and depth-limited PTC2D, 30 seeds per benchmark.}
\label{table:validation-ptc2}
\end{table}

\section{Illustrative examples}

To demonstrate FinchGE's functionalities, we present a symbolic regression experiment on the Nguyen-6 benchmark problem~\cite{uy2011benchmark}, a commonly used benchmark in symbolic regression studies. The goal is to evolve an expression that approximates the function $f(x) = \sin(x) + \sin(x + x^2)$ over the interval $x \in [-1, 1]$.

\subsection{Configuration}

FinchGE allows experiment parameters to be defined in YAML or INI file format as well as programmatically through Python dictionaries. In this example, we used the YAML format, as shown in Listing~\ref{lst:expt_config}.
 
\begin{lstlisting}[caption={YAML configuration for Nguyen-6 symbolic regression experiment}, label={lst:expt_config}]
experiment:
  random_seed: 42
  num_generations: 50
  verbose: false
  cache_type: lru
  cache_size: 128
ge:
  population_size: 500
  codon_size: 127 
  max_wraps: 6
  max_recursion_depth: 10
  genome_length: 100 
  init_type: random_genome 
  mutation_probability: 0.01
  crossover_probability: 0.5
  elite_size: 3
parallel:
  parallel_enabled: false
  executor_type: process
  max_workers: 2
  batch_size: 10
\end{lstlisting}

The configuration file consists of sections related to experiment configuration and GE parameters. The experiment configuration section includes parameters such as the random seed for reproducibility, the number of generations to run, and cache configuration. The GE parameters section defines the parameters specific to grammatical evolution, including the grammar file, population size, genome length, and initialisation strategy. Similarly, the parallel section defines the parameters related to parallel execution such as the number of workers and the backend to use for parallelisation.

\subsection{Running the experiment}

For this experiment we used the \texttt{NguyenBenchmark} class (with \texttt{version=6}), which provides the data and grammar for the Nguyen-6 symbolic regression problem. The grammar for the Nguyen-6 benchmark is shown in Listing~\ref{lst:nguyen6_grammar}. A custom grammar can be used by defining it as a string or a BNF file.

\begin{lstlisting}[caption={BNF grammar for Nguyen-6 symbolic regression experiment}, label={lst:nguyen6_grammar}]
<expr> ::= <expr> <op> <expr>
        | <func> ( <expr> )
        | <var>
        | <const>

<op> ::= + | - | * | /
<func> ::= sin | cos | exp | log | sqrt
<const> ::= 0.1 | 0.5 | 1.0 | 2.0 | 3.0 | 4.0 | 5.0
<var> ::= x0
\end{lstlisting}

The experiment can be designed using various components of the library as shown in Listing~\ref{lst:example_code}. The configuration file is parsed using the \texttt{FinchConfig} class.

\begin{lstlisting}[caption={Example code for running Nguyen-6 symbolic regression experiment}, label={lst:example_code}]
from finchge.benchmarks.regression import NguyenBenchmark
from finchge.fitness import RMSEFitness
from finchge.fitness import FitnessEvaluator
from finchge.runners.sr import SymbolicRegressionRunner
from finchge.grammar import GenotypeMapper
from finchge.core import GrammaticalEvolution
from finchge.config import FinchConfig, Keys
from finchge.utils.logger import ExperimentLogger

# Load experiment configuration
config = FinchConfig.from_file("nguyen6_config.yaml")

benchmark = NguyenBenchmark(
    version=6,
    random_state=config.experiment[Keys.RANDOM_SEED],
    train_samples=20,
    test_samples=1000
    )
X_train, y_train, X_test, y_test = benchmark.load_data()

# Load grammar from the benchmark
grammar = benchmark.grammar()

# Create genotype-phenotype mapper
mapper = GenotypeMapper(grammar=grammar,
                        max_wraps=config.ge[Keys.MAX_WRAPS],
                        max_recursion_depth=config.ge[Keys.MAX_RECURSION_DEPTH])

# Define fitness and evaluation logic
fitness_func = RMSEFitness()
runner = SymbolicRegressionRunner(
  data_train=(X_train, y_train),
  data_test=(X_test, y_test))

fitness_evaluator = FitnessEvaluator(
  fitness_functions=fitness_func,
  runner=runner,
  mapper=mapper)


# setup Experiment Logger
expt_logger = ExperimentLogger()

# create Grammatical Evolution instance and run
ge = GrammaticalEvolution(
    config=config,
    grammar=grammar,
    fitness_evaluator=fitness_evaluator,
    expt_logger=expt_logger)

result = ge.run()

# result
print("Best individual:", result.all_time_best.phenotype)
print("Fitness (RMSE):", result.all_time_best.fitness[0])


\end{lstlisting}

As introduced earlier, the \texttt{GrammaticalEvolution} class handles the evolutionary loop, logging, and checkpointing automatically. Although it provides a high-level interface to run the experiments, the evolutionary loop can also be run manually by directly using the individual components such as the evolutionary algorithms. For example, Listing \ref{lst:manual_evolutionary_loop} shows how to manually run the evolutionary loop. This gives users more control over the evolutionary process to implement custom logic such as stopping criteria or logging.

\begin{lstlisting}[caption={Running evolutionary loop manually}, label={lst:manual_evolutionary_loop}]

# initialise algorithm (GeneticAlgorithm, NSGA2, NSGA3 etc.) with required parameters.
algorithm = GeneticAlgorithm(...)

for generation in range(100):
  population = algorithm.evolve_one_generation(population)
  # custom logging, checkpointing or stopping criteria can be implemented here

\end{lstlisting}

FinchGE provides flexibility to run experiments through various abstraction levels. Besides manual control through individual components and the higher-level abstraction through the \texttt{GrammaticalEvolution} class, FinchGE includes a higher-level API inspired by scikit-learn's fit/predict interface for symbolic regression problems through the \texttt{GERegressor} class. This allows users to run symbolic regression experiments with a familiar API and minimal code as shown in Listing~\ref{lst:ge_regressor_listing}.

\begin{lstlisting}[caption={Running regression task using \texttt{GERegressor} interface.}, label={lst:ge_regressor_listing}]
import numpy as np
from finchge.fitness import RMSEFitness

rmse_fitness = RMSEFitness()

reg = GERegressor(config=config,
    grammar=grammar,
    fitness_functions=rmse_fitness,
    generations=config.experiment[Keys.NUM_GENERATIONS],
    population_size=config.ge[Keys.POPULATION_SIZE],
    random_state=config.experiment[Keys.RANDOM_SEED])

reg.fit(X_train, y_train)
print(f"Best Phenotype: {reg.best_phenotype_}")
y_pred = reg.predict(X_test)
rmse = np.sqrt(np.mean((y_test - y_pred) ** 2))
print(f"Test RMSE: {rmse}")
\end{lstlisting}

\subsection{Result analysis}

\begin{figure}[htbp]
\centering
\includegraphics[width=1\textwidth]{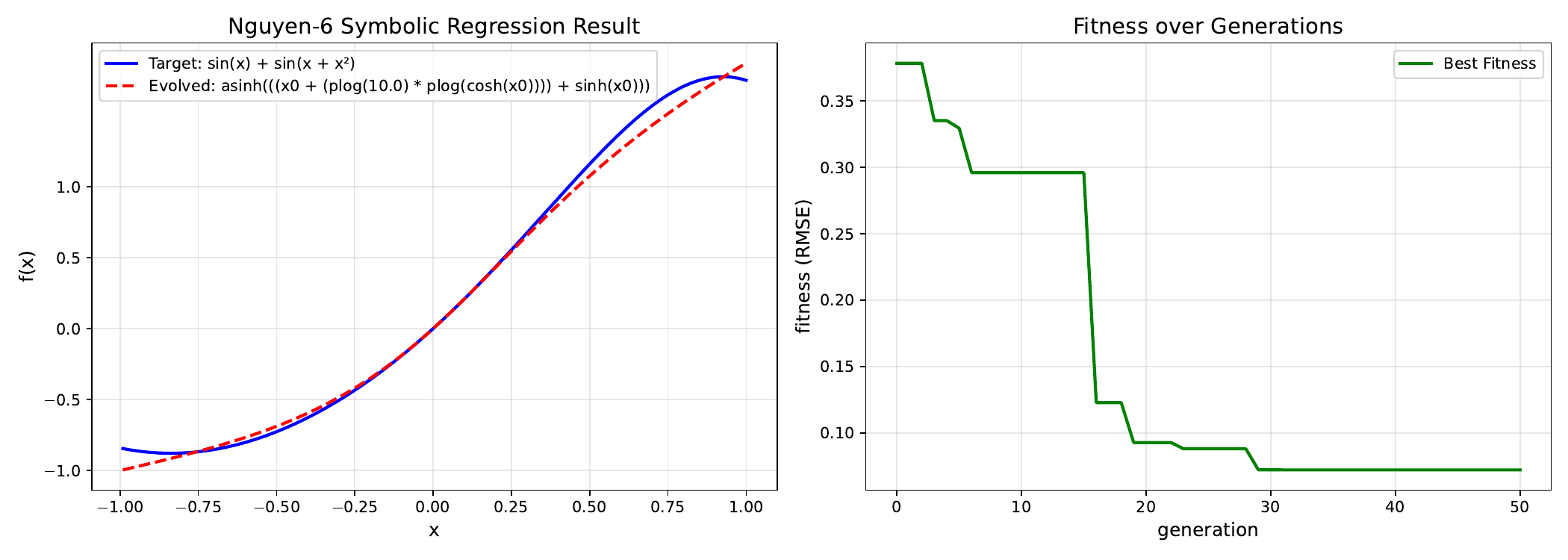}
\caption{Nguyen-6 Symbolic Regression results. The evolved solution found after 50 generations plotted against the target function (left) and the fitness curve showing the best fitness (RMSE) across generations (right).}
\label{fig:fig_results}
\end{figure}

The \texttt{GrammaticalEvolution} class can be configured to log the results of the experiments using the \texttt{ExperimentLogger} class. The population across generations can be logged for future analysis. In this example the \texttt{run} method returns an instance of the \texttt{GEResult} class, which contains the best solution and its fitness. Figure~\ref{fig:fig_results} (left) illustrates the best solution after 50 generations plotted against the target function, while Figure~\ref{fig:fig_results} (right) shows the evolution of the best fitness over the generations.

The best solution found by the experiment is $\sinh^{-1}\!\left(x + \ln(11)\cdot\ln(1+\cosh(x)) + \sinh(x)\right)$ which is a close approximation to the target function $f(x) = \sin(x) + \sin(x + x^2)$. Despite the limited training data (20 points) and the relatively short evolutionary run (50 generations), the model achieved a test RMSE of 0.0627. The fitness curve shows the stepwise improvement of the best solution over the generations, with most of the improvement occurring within the first 30 generations. This example demonstrates the use of various components in FinchGE. The components can be easily modified, for instance by switching to a different initialisation strategy or fitness function.

\section{Impact}
Many studies involving grammatical evolution are implemented with custom, one-off code, which complicates direct comparison between papers and increases the effort needed to replicate published results.
FinchGE addresses this by separating grammar handling, individual representation, evolutionary operators, and experiment control into independent layers, so that, for example, a new selection strategy or a custom fitness function can be added without modifying the grammar parser or the genotype-to-phenotype mapper. The validation in Section~\ref{sec:validation-comparison} shows this separation does not come at the cost of correctness or speed: FinchGE matches PonyGE2's fitness across all three benchmarks while running up to 4.6 times faster for tree-based initialisers.

FinchGE's file-based configuration, deterministic checkpointing, and built-in experiment logging make a full experimental setup, grammar, operators, hyperparameters, and random seeds, explicit and shareable, rather than embedded in ad-hoc scripts. This lowers the effort needed to reproduce or extend a published GE study, particularly for experiments that would otherwise require re-implementing the evolutionary loop from scratch.

The \texttt{GERegressor} scikit-learn-style interface and the ready-to-run benchmark suite (Nguyen, Keijzer, Vladislavleva for regression; Boolean logic and control problems) also make FinchGE usable directly in teaching settings, letting students experiment with GE components such as initialisation or selection strategies without first implementing the underlying evolutionary loop.

\section{Conclusions}

In this study, we presented FinchGE, an open-source Python package for grammatical evolution. The library provides a flexible, extensible interface for running GE experiments, with a focus on reproducibility. FinchGE supports both genome-based and tree-based representations, multiple initialisation strategies, and a variety of evolutionary operators and algorithms. FinchGE was validated against PonyGE2 on three symbolic regression benchmarks, showing no statistically significant difference, with mostly negligible-to-small effect sizes, in any of the 12 benchmark/initialiser comparisons after Holm-Bonferroni correction. 
The library abstracts away implementation details of the evolutionary loop while allowing users to customise key components such as operators, selection strategies, and fitness evaluation. Future work includes expanding the library's capabilities with additional evolutionary algorithms, operator strategies, and support for distributed execution environments.

\section*{Acknowledgements}
This publication has emanated from research conducted with the financial support of
Taighde Éireann - Research Ireland under Grant number 21/FFP-A/9255.

\medskip
\noindent\textbf{Declaration of use of Generative AI.} Generative AI tools assisted with editing, restructuring, and spelling/style checks during manuscript preparation; the author(s) reviewed all such content and take full responsibility for it.





\end{document}